\documentclass[letterpaper]{article}
\usepackage[preprint]{aaai2027}
\usepackage[hyphens]{url}
\usepackage{graphicx}
\usepackage{natbib}
\usepackage{caption}
\usepackage{subcaption}
\usepackage{amsmath,amssymb,booktabs,multirow}
\usepackage{colortbl}
\title{No One-Size-Fits-All: Context-Shaped Neuronal Differentiation \\ for Fully Spike-Driven LLM Conversion}
\author{
Sihang Guo\textsuperscript{\rm 1},
Chenlin Zhou\textsuperscript{\rm 1,3},
Jiaqi Wang\textsuperscript{\rm 2,3},
Qingyan Meng\textsuperscript{\rm 3}\thanks{Corresponding authors.},
Zhengyu Ma\textsuperscript{\rm 1,3}\footnotemark[\value{footnote}]
}
\affiliations{
\textsuperscript{\rm 1}Peking University, Shenzhen, China\\
\textsuperscript{\rm 2}Harbin Institute of Technology (Shenzhen), Shenzhen, China\\
\textsuperscript{\rm 3}Peng Cheng Laboratory, Shenzhen, China\\
mengqy@pcl.ac.cn, mzhygood@gmail.com\\
\textit{Accepted at AAAI 2027}
}

\begin{document}

\maketitle

\begin{abstract}
Converting pretrained large language models (LLMs) into spiking neural
networks (SNNs) offers a path toward event-driven inference. Existing
fully spike-driven conversion methods, however, typically share an interval partition
and temporal code across instances of a nonlinear primitive. We call this
a \emph{phenotype--context mismatch} when instances across layers and module
sites differ in afferent distribution and downstream sensitivity to matched
local approximation errors.
We introduce \textbf{Context-Shaped Neuronal Differentiation (CSND)}, an
offline conversion framework that specializes spiking phenotypes while
preserving fixed population routing. CSND first groups compatible primitive
instances by afferent distribution and downstream sensitivity. It then uses a
\textbf{Context-Aware Gated Neuron (CAGN)} to allocate a fixed branch budget according to
input frequency, local best-affine complexity, and downstream sensitivity.
A \textbf{BitWeave Neuron} decodes bounded-order spike co-occurrences without
increasing the simulation horizon, while \textbf{Circuit-Aware Joint Refinement}
calibrates interacting populations within Softmax and normalization modules.
Population assignments, routing rules, interval boundaries, and parameters
are fixed before inference.
Across four Qwen3.5 model scales and ten zero-shot tasks, CSND at
\(T=8\) improves mean accuracy by 0.98 percentage points and
lowers perplexity on all 12 model--corpus pairs compared with
Global-FS at \(T=16\), while remaining within 0.12 percentage points of the
artificial neural network (ANN) mean. On Qwen3.5-27B, CSND reaches
70.17\% mean accuracy, 0.24 percentage points above the ANN.
\mbox{%
  \pdfstartlink attr{/Border [0 0 0]}
    user{/Subtype /Link /A << /S /URI /URI (https://github.com/Gsh1111/CSND) >>}%
  \textcolor[rgb]{0.15,0.30,0.50}{Code on GitHub}\pdfendlink}.
\end{abstract}

\begin{figure*}[t]
  \centering
  \begin{subfigure}[b]{0.306\textwidth}
    \centering
    \includegraphics[width=\linewidth]{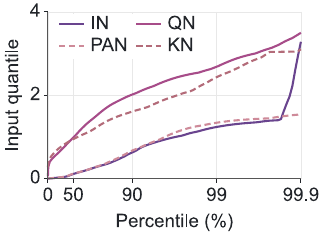}
    \caption{Site-wise shift}\label{fig:ctx-site}
  \end{subfigure}\hfill
  \begin{subfigure}[b]{0.3366\textwidth}
    \centering
    \includegraphics[width=\linewidth]{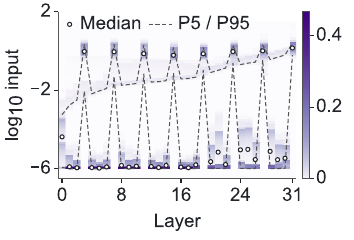}
    \caption{Layer-wise distribution}\label{fig:ctx-layer}
  \end{subfigure}\hfill
  \begin{subfigure}[b]{0.3366\textwidth}
    \centering
    \includegraphics[width=\linewidth]{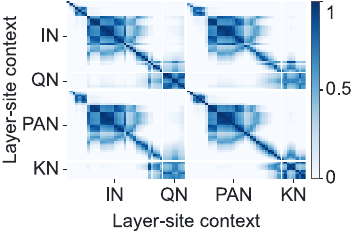}
    \caption{Layer-site interval overlap}\label{fig:ctx-overlap}
  \end{subfigure}

  \par\smallskip

  \begin{subfigure}[b]{\textwidth}
    \centering
    \includegraphics[width=\linewidth]{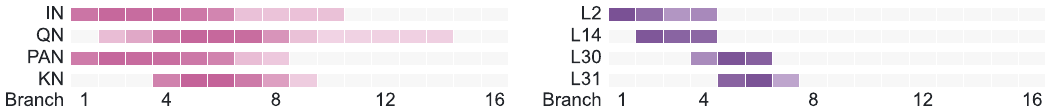}
    \caption{Input mass by branch}\label{fig:ctx-branches}
  \end{subfigure}

  \caption{Evidence of phenotype--context mismatch in Qwen3.5-9B.
  All panels use inverse-square-root inputs profiled on 64 PIQA examples.
  (a) Site-wise input quantiles.
  (b) Layer-wise log-input bin masses pooled across sites.
  (c) Pairwise intersection-over-union (IoU) of 95\% highest-density intervals (HDIs).
  IN/PAN are input/post-attention norms (32 layers), and QN/KN are query/key norms (8 layers).
  (d) Input mass over 16 fixed global branches across sites and selected IN layers.}
  \label{fig:context-heterogeneity}
\end{figure*}

\section{Introduction}
\label{sec:introduction}

Large Language Models (LLMs) achieve strong performance across language
understanding, reasoning, and generation, but their inference incurs substantial
computational and energy costs~\cite{qwen2026qwen35,luccioni2024power}. 
Inspired by the efficiency of biological neural systems, Spiking Neural Networks (SNNs) 
offer a promising alternative through event-driven computation and sparse spiking activity~\cite{davies2018loihi}.
Given the challenges of training spike-driven LLMs from
scratch~\cite{zhu2024spikegpt,xing2024spikelm},
converting pretrained artificial neural networks (ANNs) to SNNs provides
a practical alternative~\cite{chen2025fas,chen2026loss}.
A central challenge is approximating nonlinear primitives within a limited
simulation horizon.
With rate coding, integrate-and-fire (IF) and leaky integrate-and-fire (LIF)
neurons~\cite{gerstner2014neuronal,sun2026spikeocc,sun2026spikingmot}
need more time steps for finer activation resolution~\cite{bu2022optimal}, whereas Few-Spike (FS) neurons improve
expressiveness through temporal coding~\cite{stockl2021optimized} and
Hierarchically Gated (HG) neurons further enable accurate
approximation~\cite{chen2026loss}.

Nevertheless, spike-domain executability does not ensure effective specialization across contexts. 
As shown in Figure~\ref{fig:context-heterogeneity}(\subref{fig:ctx-site},\subref{fig:ctx-layer}), 
instances of the same nonlinear primitive can have different afferent
(input) distributions across layers and module sites. 
Existing conversion methods typically reuse a primitive-global interval partition and temporal code 
across all instances of a primitive~\cite{stockl2021optimized,chen2025fas,chen2026loss}. 
This one-size-fits-all design forces a neuron to spend excessive time steps or hierarchical partitions on a domain assembled from many heterogeneous contexts. 
Consequently, a neuron designed to operate effectively everywhere may, in practice, end up being specialized nowhere.

We define this failure mode as a \emph{phenotype--context mismatch}. 
Its resource-level manifestation is \emph{context--capacity misalignment}: 
a shared allocation of finite temporal and branch
capacity fails to accommodate heterogeneous approximation demands. 
Primitive identity specifies which function must be approximated, 
but does not determine which instances should share parameters, how capacity should be allocated, 
or how approximation errors propagate through a composed module.

Assigning an independent neuron phenotype to every primitive instance 
would provide maximal specialization, 
but would also introduce calibration costs. 
Some instances have overlapping input ranges
(Figure~\ref{fig:context-heterogeneity}(\subref{fig:ctx-overlap})) and similar downstream sensitivity.
We therefore propose \textbf{context-wise grouping}, which forms functional
populations from instances of the same primitive based on
afferent distribution and downstream sensitivity.
Each population shares a common parameter bundle, balancing
context-specific specialization with efficient parameter sharing.

Uneven input mass across fixed branches
(Figure~\ref{fig:context-heterogeneity}(\subref{fig:ctx-branches}))
motivates the \textbf{Context-Aware Gated Neuron (CAGN)}
for \emph{spatial phenotype differentiation}.
Inspired by input-dependent dendritic specialization and compartmentalized
nonlinear computation~\cite{cline2008regulation,
lovett2012regulation,polsky2004computational},
CAGN allocates its finite branch capacity according to
input frequency, local best-affine complexity, and downstream sensitivity.

While spatial phenotype differentiation allocates capacity over the input domain, 
temporal differentiation determines what can be decoded from a fixed spike trajectory. 
Conventional FS neurons rely on first-order readout, limiting
decoding expressiveness under a fixed simulation horizon.
Extending \(T\) improves expressiveness but also increases latency.
We therefore introduce the \textbf{BitWeave Neuron} for \emph{temporal phenotype differentiation}, 
weaving bounded-order spike co-occurrences into the same fixed-length trajectory.

CAGN and BitWeave specialize individual populations. Within a module, the
circuit connects the primitive instances that produce its output.
In composed modules such as Softmax and normalization, 
approximation errors from multiple primitives may amplify, cancel, or redirect one another. 
Consequently, independently optimal primitive approximations may not produce
the best module-level
result~\cite{li2021brecq,shao2024omniquant}. 
We achieve \emph{circuit-aware phenotype coordination} through
\textbf{circuit-aware joint refinement}. We fit interacting populations on
captured ANN module inputs and accept updates based on held-out module loss.

\begin{figure*}[t]
    \centering
    \includegraphics[width=\textwidth]{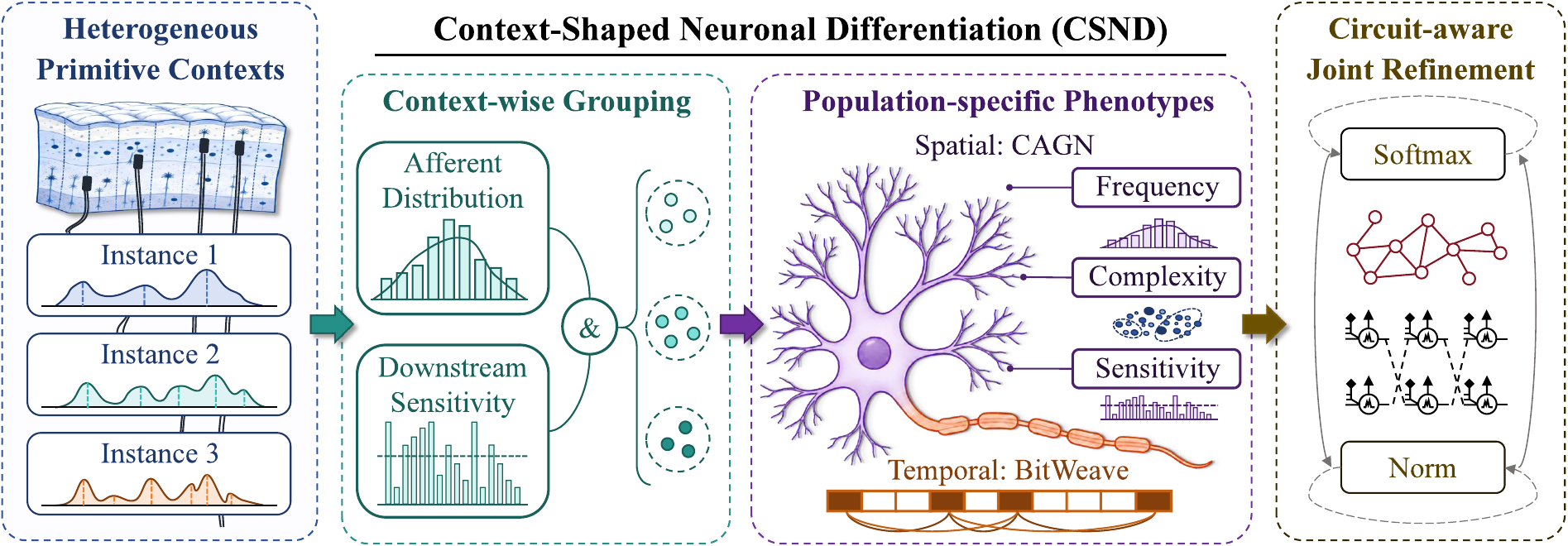}
    \caption{CSND conversion pipeline. We group primitive instances by
    afferent distribution and downstream sensitivity. CAGN partitions each
    population's input range, and BitWeave decodes bounded-order spike
    co-occurrences over \(T\) steps. Joint refinement calibrates interacting
    populations within Softmax and normalization modules. Population assignments,
     interval boundaries, and parameters are fixed before inference.}
    \label{fig:csnd-pipeline}
\end{figure*}

Together, context-wise grouping, spatial and temporal phenotype
differentiation, and circuit-aware phenotype coordination form
the proposed \textbf{Context-Shaped Neuronal Differentiation (CSND)} framework,
as illustrated in Figure~\ref{fig:csnd-pipeline}.

Our contributions are summarized as follows:

\begin{itemize}
    \item \textbf{Context-wise grouping.}
    We identify phenotype--context mismatch and group primitive instances
    into functional populations based on afferent distribution and downstream sensitivity.

    \item \textbf{Spatial phenotype differentiation.}
    CAGN allocates a fixed branch budget per population by input frequency,
    local best-affine complexity, and downstream sensitivity.

    \item \textbf{Temporal phenotype differentiation.}
    BitWeave enriches the decoding of fixed-length spike trajectories
    through bounded-order spike co-occurrences.

    \item \textbf{Circuit-aware phenotype coordination.}
    Joint refinement tunes interacting populations in composed modules
    to improve module-level fidelity.
\end{itemize}

\section{Related Work}
\label{sec:related_work}

\subsection{Spike-Driven Language Models}

\citet{zhu2024spikegpt} and \citet{xing2024spikelm} build language models
around spike-compatible representations, whereas ANN-to-SNN
conversion reuses pretrained networks. SpikeLLM interprets spiking neurons as
generalized quantizers and allocates temporal representation according to
channel saliency~\cite{xing2025spikellm}. FAS combines model adaptation with
coarse-to-fine calibration to reduce conversion errors~\cite{chen2025fas},
while LAS enables fully spike-driven conversion using specialized neurons for
activation outliers and nonlinear Transformer
operators~\cite{chen2026loss}.
However, these methods leave open which instances of a primitive should share
a spiking phenotype based on afferent distribution and downstream sensitivity.

\subsection{Few-Spike Neurons for Nonlinear Approximation}

FS neurons learn time-step-specific threshold, reset, and readout parameters to
approximate nonlinear functions with few
spikes~\cite{stockl2021optimized}. Temporal, spatio-temporal, multi-threshold,
and multi-basis designs further expand the representational repertoire
available within a short simulation
window~\cite{comsa2020temporal,jeong2024accurate,jiang2024spatio,
li2024deep,wang2026training}. \citet{chen2026loss} additionally introduce a
Hierarchically Gated (HG) neuron that assigns different input intervals
to local FS sub-neurons.
However, they leave two questions open: how to distribute a fixed branch
budget across context-dependent input regions, and how to use spike
co-occurrences when decoding a fixed-length trajectory.

\subsection{Capacity Allocation and Module Reconstruction}

Existing studies adapt spike representations to activation
statistics~\cite{zheng2026distribution}, optimize numerical
ranges~\cite{jung2019learning}, and allocate quantization precision
according to layer sensitivity~\cite{dong2020hawq,shen2020qbert}.
However, they do not explicitly address how to allocate branches within a population according to
input frequency, local best-affine complexity, and downstream sensitivity.
Reconstruction-based compression preserves computational dependencies
through block-level reconstruction and calibrated
optimization~\cite{li2021brecq,shao2024omniquant,egiazarian2024extreme}.
These methods focus on numerical quantization, leaving joint refinement
of interacting spiking primitives within composed modules open.

\section{Method}
\label{sec:method}

\subsection{Overview}
\label{sec:method_overview}

A nonlinear primitive \(f_p\) is a function type, such as the exponential
function (Exp) or the reciprocal square root function (Rsqrt).
A primitive instance \(u\) applies \(f_p\) at a layer and module site,
which define its context. Using a pretrained ANN and offline calibration
data, CSND groups compatible instances into functional populations.
For population \(g\), let \(\mathcal U_g\) denote its set of instances and
\(p(g)\) the index of their shared primitive type.
Instances in \(\mathcal U_g\) share \(f_{p(g)}\) and a population-specific
neuronal phenotype. Its \(M=8\) disjoint CAGN intervals are denoted by
\(\mathcal A_g=\{A_{g,m}\}_{m=1}^{M}\), where \(m\) indexes intervals within
population \(g\). Each interval \(A_{g,m}\) has parameters \(\Theta_{g,m}\)
for spike generation and BitWeave decoding.
At inference, the fixed layer--site route selects population \(g\), and
a hard gate selects interval \(m\) based on the input \(x\), yielding
\(\hat f_g(x)\), where \(\hat f_g\) approximates \(f_{p(g)}\).

Figure~\ref{fig:csnd-pipeline} shows how CSND profiles primitive instances,
groups them into functional populations, fits their phenotypes, and jointly
refines populations within modules.
Population assignments, interval boundaries, parameter bundles,
and population routes are fixed before inference.

\subsection{Context-Wise Grouping}
\label{sec:activity_profiling}
\label{sec:context_grouping}

For each primitive instance \(u\), an input histogram \(H_u\) represents
its afferent distribution, and a sensitivity signature \(S_u\)
represents its downstream sensitivity. In region \(r\) and trial \(k\),
we perturb the same outputs by \(\pm\delta_k\) at a realized sum of squared errors (SSE)
\(E_k=\lVert\delta_k\rVert_2^2\), matched across regions. The sign-averaged
KL divergence between clean and perturbed output distributions at the final
logits is \(\Delta_k\). The through-origin slope is
\begin{equation}
  S_{u,r}=\frac{\sum_k E_k\Delta_k}{\sum_k E_k^2}.
  \label{eq:matched_sse_signature}
\end{equation}

We rebin \(H_u\) and \(H_v\) on common edges and smooth their bin
probabilities to obtain \(p_u\) and \(p_v\). Let \(R_u,R_v\) be the measured
sensitivity regions and \(\ell_{u,r}=\log(S_{u,r}+\epsilon)\) with \(\epsilon>0\).
For \(R=R_u\cap R_v\ne\varnothing\), we define
\[
  \begin{aligned}
  d_{\mathrm{in}}(H_u,H_v)
    &=\tfrac12\big[D_{\mathrm{KL}}(p_u\Vert p_v)+D_{\mathrm{KL}}(p_v\Vert p_u)\big],\\
  d_{\mathrm{sens}}(S_u,S_v)
    &=\sqrt{\frac{1}{|R|}\sum_{r\in R}(\ell_{u,r}-\ell_{v,r})^2}.
  \end{aligned}
\]
We compare instances of the same primitive across layers and module
sites. A pair is compatible if \(|R|/|R_u\cup R_v|\geq 0.5\) and both
\(d_{\mathrm{in}}\leq\tau_{\mathrm{in}}\) and
\(d_{\mathrm{sens}}\leq\tau_{\mathrm{sens}}\) hold. Complete-link clustering
merges groups only if all cross-group pairs are compatible. We set
\(\tau_{\mathrm{in}}=\tau_{\mathrm{sens}}=2\) to balance parameter sharing and
conversion fidelity.

Within each population, we pool the instances' input histograms and
sensitivity signatures. All instances in the population
share its CAGN intervals and BitWeave parameters.

\paragraph{Supporting afferent representation with CATN.}
\label{sec:adaptive_afferent}
\label{sec:catn}
For identity reconstruction, \textbf{Context-Aware Threshold Neuron (CATN)}
groups contexts across layers and sites by complete-link clustering with
its own symmetric KL threshold \(\tau_{\mathrm{enc}}=0.1\). Eligible
contexts share their encoder role, module type, and encoding conventions.
Each representation population \(h\) encodes inputs in \(T\) steps over
\(B=4\) ranges with strictly increasing boundaries
\(\mathcal B_h=\{b_{h,0},\ldots,b_{h,B}\}\).
Clip \(|x|\) to \([b_{h,0},b_{h,B}]\) to obtain \(x_c\). Select range \(k\)
by \(x_c\in[b_{h,k},b_{h,k+1})\), including \(b_{h,B}\) in the last range.
With \(\delta_{h,k}=b_{h,k+1}-b_{h,k}\) and \(r_0=x_c-b_{h,k}\), CATN computes
\[
  \begin{aligned}
    c_t &=
    \mathbb I[r_{t-1}>\delta_{h,k}2^{-t}]\,\delta_{h,k}2^{-t},
    & r_t &= r_{t-1}-c_t,\\
    \hat x &=
    \operatorname{sign}(x)
    \left(b_{h,k}+\sum_{t=1}^{T}c_t\right).
  \end{aligned}
\]
Dynamic programming chooses \(\mathcal B_h\) to minimize expected
reconstruction SSE. Signed roles restore sign, and probability roles preserve
exact zero.

\begin{table*}[!t]
\centering
\small
\setlength{\tabcolsep}{2.1pt}
{\renewcommand{\arraystretch}{1}
\begin{tabular}{llccccccccccc@{\hspace{5pt}}|ccc}
\toprule
& & \multicolumn{11}{c@{\hspace{5pt}}|}{Zero-shot Accuracy (\%) $\uparrow$} &
\multicolumn{3}{c}{Perplexity $\downarrow$} \\
\cmidrule(lr){3-13}\cmidrule(l){14-16}
Model & Method & PIQA & ARC-e & ARC-c & OBQA & WG & COPA &
WSC & RTE & HQA & HS & Avg. Acc. & W2 & C4 & PG-19 \\
\midrule
\multirow{4}{*}{\shortstack[l]{Qwen3.5\\(2B)}}
 & ANN & \textbf{72.14} & \textbf{70.66} & \textbf{38.65} & \underline{26.00} & \underline{62.19} & \textbf{77.00} & \textbf{82.05} & 63.90 & \textbf{32.50} & \textbf{41.25} & \textbf{56.63} & \textbf{11.00} & \textbf{12.58} & \textbf{14.82} \\
 & Global-FS ($T=8$) & 69.75 & 67.42 & 35.32 & 23.80 & 59.67 & 71.00 & 76.56 & 62.82 & 29.58 & 38.69 & 53.46 & 19.87 & 18.60 & 20.11 \\
 & Global-FS ($T=16$) & 71.38 & 69.28 & 37.12 & 25.60 & 61.64 & 75.00 & 78.39 & \underline{64.62} & \underline{31.63} & 40.36 & 55.50 & 12.03 & 13.82 & 15.17 \\
 & \textbf{CSND ($T=8$, Ours)} & \underline{72.03} & \underline{70.12} & \underline{37.97} & \textbf{26.60} &
 \textbf{62.43} & \underline{76.00} & \underline{79.49} & \textbf{65.34} & \textbf{32.50} & \underline{41.01} & \underline{56.35} &
 \underline{11.27} & \underline{12.65} & \underline{14.86} \\
\midrule
\multirow{4}{*}{\shortstack[l]{Qwen3.5\\(4B)}}
 & ANN & \textbf{77.75} & \underline{81.44} & \textbf{51.88} & \textbf{29.20} & \underline{69.69} & \textbf{86.00} & \textbf{84.98} & \underline{73.29} & \textbf{41.65} & \textbf{49.34} & \textbf{64.52} & \textbf{9.67} & \underline{10.26} & \textbf{10.69} \\
 & Global-FS ($T=8$) & 76.06 & 78.75 & 48.72 & 26.60 & 66.30 & 78.00 & 82.05 & 70.76 & 39.53 & 46.47 & 61.32 & 15.20 & 13.25 & 16.38 \\
 & Global-FS ($T=16$) & \underline{77.26} & 80.35 & 50.77 & 27.80 & 68.59 & 83.00 & 83.52 & \underline{73.29} & 40.85 & 48.37 & 63.38 & 11.37 & 10.75 & 11.29 \\
 & \textbf{CSND ($T=8$, Ours)} & \textbf{77.75} & \textbf{81.48} & \underline{51.37} & \underline{28.60} &
 \textbf{69.77} & \underline{84.00} & \underline{84.25} & \textbf{74.73} & \underline{41.43} & \underline{49.10} & \underline{64.25} &
 \underline{9.71} & \textbf{10.10} & \underline{10.72} \\
\midrule
\multirow{4}{*}{\shortstack[l]{Qwen3.5\\(9B)}}
 & ANN & \textbf{79.38} & \underline{81.44} & \textbf{54.44} & \textbf{32.80} & \textbf{73.24} & \underline{90.00} & \textbf{88.28} & \underline{81.59} & \textbf{44.44} & \textbf{54.12} & \textbf{67.97} & \textbf{7.49} & \textbf{8.95} & \textbf{8.71} \\
 & Global-FS ($T=8$) & 76.71 & 79.12 & 51.11 & 30.20 & 68.35 & 82.00 & 84.98 & 79.78 & 41.07 & 52.21 & 64.55 & 11.95 & 11.37 & 10.46 \\
 & Global-FS ($T=16$) & 78.13 & 81.23 & 52.56 & 31.80 & 70.80 & 87.00 & \underline{87.18} & 81.23 & 43.19 & 53.57 & 66.67 & 8.41 & 9.73 & 8.96 \\
 & \textbf{CSND ($T=8$, Ours)} & \underline{79.11} & \textbf{81.82} & \underline{53.84} & \underline{32.40} &
 \underline{71.43} & \textbf{91.00} & \textbf{88.28} & \textbf{81.95} & \underline{44.29} & \underline{54.03} & \underline{67.81} &
 \underline{7.52} & \underline{8.97} & \underline{8.78} \\
\midrule
\multirow{4}{*}{\shortstack[l]{Qwen3.5\\(27B)}}
 & ANN & 81.34 & \underline{85.10} & \underline{59.64} & \underline{34.60} & \underline{78.53} & \textbf{91.00} & \underline{89.38} & \textbf{73.65} & \underline{47.88} & \underline{58.20} & \underline{69.93} & \textbf{6.63} & \textbf{7.78} & \textbf{7.24} \\
 & Global-FS ($T=8$) & 80.47 & 83.08 & 57.08 & 33.20 & 76.64 & 83.00 & 87.18 & 68.59 & 45.83 & 56.12 & 67.12 & 10.02 & 10.10 & 9.94 \\
 & Global-FS ($T=16$) & \underline{81.45} & 84.89 & 59.22 & \underline{34.60} & 78.14 & \underline{88.00} & 89.01 & 70.76 & 47.36 & 57.73 & 69.12 & 6.85 & 8.29 & 8.07 \\
 & \textbf{CSND ($T=8$, Ours)} & \textbf{81.99} & \textbf{85.65} &
 \textbf{59.90} & \textbf{35.80} & \textbf{78.93} & \textbf{91.00} &
 \textbf{89.74} & \underline{72.20} & \textbf{48.24} & \textbf{58.26} &
 \textbf{70.17} & \underline{6.65} &
 \underline{7.81} & \underline{7.28} \\
\bottomrule
\end{tabular}}
\caption{Raw zero-shot accuracy and perplexity (PPL), ranked within each Qwen3.5
model size. Avg.\ Acc.\ is the unweighted ten-task mean (\%). WSC denotes
WSC273 and W2 denotes WikiText-2. In Tables~\ref{tab:main_results}--\ref{tab:theoretical_energy},
bold and underlined values indicate the best and second-best distinct results,
respectively, for accuracy, perplexity, latency, peak memory, and estimated synaptic energy.}
\label{tab:main_results}
\end{table*}

\subsection{Spatial Phenotype Differentiation with CAGN}
\label{sec:cagn}

Let \(P_g\) be the pooled afferent distribution from calibration and
\(n_{g,j}\) the count in fine bin \(I=I_{g,j}\). In region \(R_{g,r}\),
\(S_{g,r}\) averages the slopes \(S_{u,r}\) (Eq.~\eqref{eq:matched_sse_signature})
over measured instances \(u\in\mathcal U_g\), weighted by their regional
input counts. For each bin intersecting the trainable domain, CAGN combines
input frequency \(F_{g,j}\), local best-affine complexity \(C_{g,j}\),
and downstream sensitivity \(S_{g,j}\):
\[
  \begin{aligned}
    F_{g,j} &= P_g(I)=\frac{n_{g,j}}{\sum_k n_{g,k}},\\
    C_{g,j} &= \min_{\alpha,\gamma}\frac{1}{|I|}
      \int_I \bigl(f_{p(g)}(x)-\alpha x-\gamma\bigr)^2\,dx,\\
    S_{g,j} &= \sum_r \frac{|I\cap R_{g,r}|}{|I|}\,S_{g,r},\\
    \bar X_{g,j} &= \lim_{\epsilon\downarrow 0}
      \frac{X_{g,j}}{\max_k X_{g,k}+\epsilon},
      \quad X\in\{F,C,S\},\\
    W_{g,j} &= \lambda_F\bar F_{g,j}+\lambda_C\bar C_{g,j}
      +\lambda_S\bar S_{g,j}.
  \end{aligned}
\]
Here \(|\cdot|\) denotes interval length. We estimate \(C_{g,j}\) as the mean
squared residual of a uniform-grid affine fit. Each signal is normalized
over these bins within its population, with all-zero signals contributing
zero. We use \((\lambda_F,\lambda_C,\lambda_S)=(0.5,0.25,0.25)\) and zero
the weights of omitted signals in allocation ablations.
CAGN partitions each trainable domain into \(M=8\) disjoint intervals
of approximately equal cumulative \(W\) subject to primitive-specific
hard bounds. A hard gate activates exactly one branch per input.

\subsection{Temporal Phenotype Differentiation with BitWeave}
\label{sec:bitweave}

Let \(x_g\) be \(x\) after the deployment transform and clamp, and
\(m=m_g(x)\) the interval selected for \(x_g\). Let \(a,b\) be the endpoints
of \(A_{g,m}\) and \(\Delta=b-a\). Starting from \(v_0=x_g\) and \(z_0=0\),
the branch updates \(v_t=v_{t-1}-h_t z_{t-1}\) and emits \(z_t=\mathbb I[v_t>\theta_t]\).
Binary subdivision of the interval initializes the firing thresholds and
resets, with \(h_1^{(0)}=0\) and
\[
  \begin{aligned}
    \theta_t^{(0)} &= a+\Delta 2^{-t} && (1\le t\le T),\\
    h_t^{(0)} &= \Delta 2^{1-t} && (2\le t\le T).
  \end{aligned}
\]
With branch parameters \(\Theta\), the BitWeave branch output \(D_q\)
uses spike co-occurrences up to order \(q\) over \([T]=\{1,\ldots,T\}\):
\[
  \begin{aligned}
    D_q(x_g;\Theta)
      &= \sum_{\substack{\mathcal J\subseteq[T]\\|\mathcal J|\le q}}
         \beta_{\mathcal J}\prod_{t\in\mathcal J}z_t(x_g;\Theta),\\
    \hat f_g(x) &= D_q\bigl(x_g;\Theta_{g,m_g(x)}\bigr).
  \end{aligned}
\]
The decoder contains
\(K(T,q)=\sum_{d=0}^{q}{T\choose d}\) coefficients. Thus \(q=1\) recovers
biased FS, intermediate \(q\) introduces structured interactions without
increasing \(T\), and \(q=T\) spans the full binary temporal code.

To initialize the decoder, we evaluate the analytic target
\(y_i=f_{p(g)}(x_i)\) on a uniform grid in \(A_{g,m}\). The initialized
spikes give the feature matrix
\(\Phi_{i,\mathcal J}=\prod_{t\in\mathcal J}z_t^{(0)}(x_i)\), including
the constant feature for \(\mathcal J=\varnothing\). Ridge regression gives
the initial decoder coefficients
\[
  (\Phi^\top\Phi+\lambda I)\boldsymbol{\beta}^{(0)}
  =\Phi^\top\mathbf{y},\qquad \lambda=10^{-8}.
\]
For each population--interval pair \((g,m)\), we then fit the encoder and
decoder jointly by minimizing the squared error on the analytic target,
\[
  \Theta_{g,m}^{*}
  =
  \underset{\Theta}{\operatorname{argmin}}
  \mathbb E_{x\sim P_g(\,\cdot\,\mid A_{g,m})}
  \left[
    \bigl(D_q(x;\Theta)-f_{p(g)}(x)\bigr)^2
  \right].
\]
Here
\(\Theta_{g,m}=\{\theta_t,h_t\}_{t=1}^{T}
\cup\{\beta_{\mathcal J}:|\mathcal J|\leq q\}\).
Training uses hard spikes and a surrogate gradient. With normalized
pre-activation \(s_t=(v_t-\theta_t)/(|v_t|+1)\),
\[
  z_t=\mathbb I[s_t>0]\quad\text{(forward)},\qquad
  \left.\frac{\partial z_t}{\partial s_t}\right|_{\mathrm{backward}}
  = [1-|s_t|]_+ ,
\]
where \([a]_+=\max(a,0)\). The surrogate supplies gradients to the thresholds
and resets, and decoder coefficients receive ordinary gradients.

\subsection{Circuit-Aware Phenotype Coordination}
\label{sec:circuit_refinement}
\label{sec:deployment}

Independent fitting approximates each primitive within its CAGN intervals.
Joint refinement targets the ANN's Softmax and normalization module outputs
by tuning selected populations within each module's circuit. Topology analysis
selects the populations to refine. Starting from their independently fitted parameters,
we jointly update the interval-local firing thresholds \(\theta_t\), resets
\(h_t\), and BitWeave coefficients \(\beta_{\mathcal J}\) of those
populations. The pretrained backbone, population assignments, CATN
parameters, CAGN interval boundaries, and all other populations remain
fixed, as do \(T\) and \(q\). We split captured ANN module inputs and targets
by sample or call identity into fitting and held-out sets. On the fitting
set, we minimize the context-balanced loss based on the mean squared
error (MSE) of the module outputs
\[
  \mathcal L_{\mathrm{circuit}}
  =\frac{1}{|\mathcal C|}\sum_{c\in\mathcal C}
  \frac{\operatorname{MSE}(\widehat{\mathcal M}_c(X;\Theta),\mathcal M_c(X))}
       {\mathbb E[\mathcal M_c(X)^2]+\epsilon},
\]
where \(\mathcal C\) indexes the participating module contexts,
\(\mathcal M_c\) is the ANN module, and \(\widehat{\mathcal M}_c\) is its
spike-domain counterpart.
For an instance routed to population \(g\), refinement uses the current
\(\hat f_g\) and a finite analytic proxy \(\rho_{p(g)}\):
\[
  \widetilde y_g(x)
  =\hat f_g(\operatorname{sg}(x))
  +\rho_{p(g)}(x)-\operatorname{sg}\!\left(\rho_{p(g)}(x)\right),
\]
where \(\operatorname{sg}\) denotes stop-gradient. The forward value is
\(\hat f_g(x)\). Input gradients follow \(\rho_{p(g)}\), and gradients to
the branch parameters flow through \(\hat f_g\). We use the analytic
primitive as \(\rho_{p(g)}\), with inputs clamped below at \(10^{-6}\)
for inverse and inverse square root and above at \(10\) for exponential.
The triangular spike surrogate
therefore differentiates parameters within a trainable BitWeave Neuron, whereas
this forward-preserving proxy carries gradients between neighboring primitives.
For each circuit, we accept the jointly refined populations at the checkpoint
with the lowest held-out normalized module loss only if that loss is lower
than for the independently fitted populations.

\paragraph{Deployment Scope.}
Assembly verifies that disjoint intervals cover each deployment clamp and
binds every converted site to its fixed route. CATN encodes intermediate
activations at representation boundaries. For each converted primitive instance,
CAGN selects one interval and its BitWeave Neuron computes the output over
\(T\) steps. This implements Exp and Inverse in Softmax, Square and Rsqrt in
normalization, and SiLU, Sigmoid, and Softplus in gating. Each converted
instance uses its assigned spiking approximation without analytic fallback.
Token embeddings, rotary position encoding (RoPE), and the LM head
use floating point.

\section{Experiments}
\label{sec:experiments}

\subsection{Experimental Setup}
\label{sec:experimental_setup}

\paragraph{Models and tasks.}
We evaluate Qwen3.5~\cite{qwen2026qwen35} (2B, 4B, 9B, 27B) on ten
zero-shot tasks: PIQA~\cite{bisk2020piqa}, ARC-Easy/Challenge~\cite{clark2018think},
OpenBookQA~\cite{mihaylov2018can}, WinoGrande~\cite{sakaguchi2020winogrande},
COPA~\cite{roemmele2011choice}, WSC273~\cite{levesque2012winograd},
RTE~\cite{wang2019glue}, HEAD-QA~\cite{vilares2019head}, and
HellaSwag~\cite{zellers2019hellaswag}, with perplexity evaluated on
WikiText-2~\cite{merity2017pointer}, C4~\cite{raffel2020exploring}, and
PG-19~\cite{rae2020compressive}.
ARC-Easy/Challenge, OpenBookQA, and WSC273 use test splits;
others use validation splits.
We score raw conditional likelihood and report the unweighted ten-task mean.

\paragraph{Conversion and baselines.}
Global-FS and CSND share 1,000 C4 validation samples (at most 2,048
tokens each), disjoint from C4 perplexity evaluation.
Independent primitive fitting uses SGD (300 steps, batch size 16,
constant learning rate \(3\times10^{-4}\)).
For the main evaluation, one converted checkpoint per configuration is
reused across all tasks.
Across five calibration corpora, 	CSND on Qwen3.5-2B achieves
56.31--56.36\% accuracy with 62--67 functional populations,
indicating robustness to calibration corpus selection
(Table~\ref{tab:supp-calibration-corpora}).

We compare ANN, Global-FS (\(T=8,16\)), and CSND (\(T=8\)).
Global-FS follows LAS's HG design~\cite{chen2026loss} with
primitive-global hand-crafted partitions and FS parameters.
CSND uses \(q=2\), \(M=8\) CAGN branches per functional population,
and \(B=4\) CATN ranges per representation population
(Table~\ref{tab:supp-branch-budgets}).
Unless stated otherwise, ablations use Qwen3.5-2B and vary only
the named factor. Paired methods share ANN checkpoints and
evaluation settings.

\subsection{End-to-End Results}
\label{sec:main_results}

Table~\ref{tab:main_results} shows that CSND at \(T=8\)
outperforms Global-FS at \(T=16\) on all 40 model--task pairs
and all 12 perplexity evaluations, while remaining within
0.12 percentage points of the ANN mean.
Using the same Qwen3.5-2B checkpoint, we adapt FAS~\cite{chen2025fas}
and SpikeLLM~\cite{xing2025spikellm} for comparison.
CSND outperforms both at half their simulation horizon
(Table~\ref{tab:matched_2b}).

\begin{table}[t]
  \centering
  \small
  \setlength{\tabcolsep}{4.6pt}
  \begin{tabular}{@{}lcc@{}}
    \toprule
    Method & Avg. Acc. (\%) \(\uparrow\) & W2 PPL \(\downarrow\) \\
    \midrule
    Global-FS ($T=8$) & 53.46 & 19.87 \\
    Global-FS ($T=16$) & \underline{55.50} & \underline{12.03} \\
    FAS ($T=8$) & 51.74 & 15.33 \\
    FAS ($T=16$) & 52.24 & 14.01 \\
    SpikeLLM ($T=8$) & 46.97 & 32.83 \\
    SpikeLLM ($T=16$) & 51.81 & 16.05 \\
    \midrule
    \textbf{CSND ($T=8$, Ours)} & \textbf{56.35} & \textbf{11.27} \\
    \bottomrule
  \end{tabular}
  \caption{Qwen3.5-2B baselines under Table~\ref{tab:main_results}'s evaluation protocol.
  Accuracy averages ten zero-shot tasks equally using raw conditional likelihood.
  W2 PPL is WikiText-2 perplexity. FAS uses \(L=8\) and SpikeLLM uses
  W4A4 at both horizons.}
  \label{tab:matched_2b}
\end{table}

Across four OPT~\cite{zhang2022opt} scales (2.7B--30B) and seven tasks,
CSND at \(T=8\) achieves 64.67\% mean zero-shot accuracy versus 64.24\%
for reproduced LAS~\cite{chen2026loss} at \(T=16\)
(Table~\ref{tab:supp-opt-scales}).

\subsection{Component Analysis}
\label{sec:component_ablations}

\paragraph{Sensitivity diagnosis.}
\label{sec:exp_sensitivity}
On Qwen3.5-2B/PIQA, we apply Eq.~\eqref{eq:matched_sse_signature}
to 16 empirical quantile regions per tested Exp, Inverse, and SiLU
instance, perturbing the same 32 output coordinates per region and
support seed at target SSEs of \(3\times10^{-5}\), \(10^{-4}\),
and \(3\times10^{-4}\).
At layer 3, the maximum-to-minimum regional output-KL slope ratios
are \(4.2\times\), \(6.0\times\), and \(9.6\times\) for SiLU,
Inverse, and Exp, respectively.
The regional ordering can also reverse during propagation.
For Inverse, the correlation between input quantile and hidden-state
sensitivity reverses from \(0.968\) after intervention to \(-0.368\)
at layer~23 (Figure~\ref{fig:supp-matched-sse}), motivating the use
of downstream sensitivity for grouping and allocation.

\paragraph{Context-wise grouping.}
\label{sec:exp_organize}
Tables~\ref{tab:ablation_organize} and~\ref{tab:supp-thresholds} show
that context-wise grouping uses 66 populations instead of 272, with
a 0.04-percentage-point accuracy loss relative to per-instance fitting. At 66 populations, grouping by input histogram
and sensitivity signature improves accuracy by 3.03 and 0.14 points
over random and sensitivity-only grouping, respectively. With nearly
matched stored capacity
(528 vs.\ 532 branches; 19,536 vs.\ 19,684 decoder coefficients),
context-wise grouping improves accuracy by 0.20 percentage points and reduces
perplexity by 0.31 over primitive-global sharing.

\begin{table}[t]
  \centering
  \small
  \setlength{\tabcolsep}{2.5pt}
  \begin{tabular*}{\columnwidth}
    {@{\extracolsep{\fill}}lrcc@{}}
    \toprule
    Variant & \# Pop. & Avg.\ Acc.\ (\%) $\uparrow$
      & W2 PPL $\downarrow$ \\
    \midrule

    \rowcolor[gray]{0.92}[0pt][\tabcolsep]
    \multicolumn{4}{@{}l}{\textit{(a) Sharing scope}} \\
    Primitive-global & 7   & 55.67 & 12.08 \\
    Site-wise        & 19  & 55.82 & 11.86 \\
    Layer-wise       & 128 & 56.03 & 11.63 \\
    Per-instance     & 272 & \textbf{56.39} & \textbf{11.25} \\
    \textbf{Context-wise}
                     & 66  & \underline{56.35} & \underline{11.27} \\
    \midrule

    \rowcolor[gray]{0.92}[0pt][\tabcolsep]
    \multicolumn{4}{@{}l}{\textit{(b) Grouping criterion}} \\
    Random           & 66 & 53.32 & 14.81 \\
    Histogram only   & 66 & 56.18 & 11.53 \\
    Sensitivity only & 66 & \underline{56.21} & \underline{11.39} \\
    \textbf{Histogram + Sensitivity}
                     & 66 & \textbf{56.35} & \textbf{11.27} \\
    \midrule

    \rowcolor[gray]{0.92}[0pt][\tabcolsep]
    \multicolumn{4}{@{}l}{\textit{(c) Near-matched capacity}} \\
    Primitive-global & 7  & \underline{56.15} & \underline{11.58} \\
    \textbf{Context-wise}
                     & 66 & \textbf{56.35} & \textbf{11.27} \\
    \bottomrule
  \end{tabular*}
  \caption{Context-wise grouping ablations on Qwen3.5-2B.
  All variants share \(T=8\), order-2 BitWeave, and calibration,
  fitting, refinement, and evaluation protocols.
  (a,b) use eight branches per population. Ranks are within each block.}
  \label{tab:ablation_organize}
\end{table}

\begin{figure}[!b]
  \centering
  \includegraphics[width=\columnwidth]{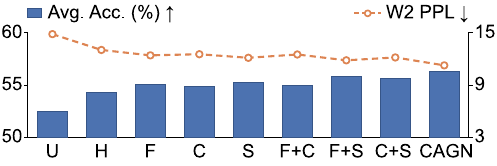}
  \caption{CAGN allocation ablation on Qwen3.5-2B. U and H use uniform-width and hand-crafted
  fixed intervals. F/C/S denote frequency, complexity, and sensitivity.
  All variants use eight trainable branches per population at \(T=8\)
  with fixed population routes and fitting budgets.}
  \label{fig:cagn_allocation}
\end{figure}

\paragraph{CAGN allocation.}
\label{sec:exp_differentiate}
Under fixed populations and branch budget, no single or paired allocation
signal in Figure~\ref{fig:cagn_allocation} matches the complete CAGN.
Adding complexity to frequency and sensitivity improves accuracy by 0.48 percentage points and
lowers PPL by 0.58. Figure~\ref{fig:supp-cagn-ranks} and
Table~\ref{tab:supp-cagn-fusion} show signal ranks and fusion controls.

\begin{figure*}[t]
  \centering
  \includegraphics[width=\textwidth,height=143bp]{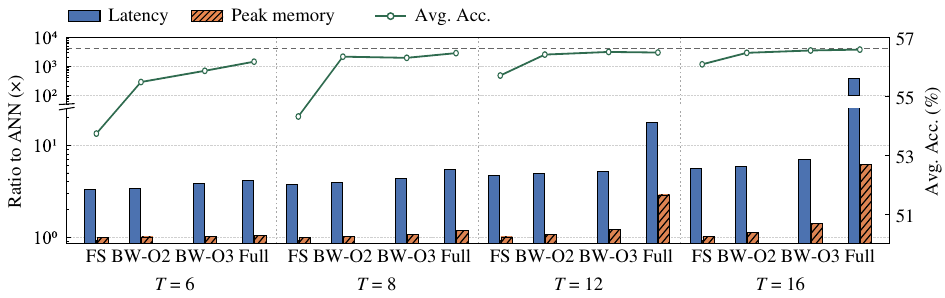}
  \caption{BitWeave order and horizon on Qwen3.5-2B.
  Bars show latency and peak GPU memory as ratios to the ANN on eight
  NVIDIA L20 GPUs (batch size 16, sequence length 1,024). The solid line
  shows mean accuracy across ten tasks, and the dashed line marks the
  ANN reference (56.63\%).}
  \label{fig:bitweave_accuracy_cost}
\end{figure*}

\paragraph{BitWeave decoding.}
\label{sec:exp_integrate}
With other components fixed, FS uses first-order decoding, BW-O2/O3
retain orders through two/three, and Full uses all orders. At \(T=8\),
BW-O2 raises accuracy from 54.32\% to 56.35\% over FS, increasing
ANN-normalized latency from \(3.80\times\) to \(3.98\times\) and peak memory
from \(1.01\times\) to \(1.03\times\). Full gains 0.12 points over BW-O2
at \(T=8\) with \(5.43\times\) latency and \(1.19\times\) peak memory.
Its latency reaches \(379\times\) at \(T=16\) (Figure~\ref{fig:bitweave_accuracy_cost}).
Table~\ref{tab:supp-decoder-capacity} compares decoders at similar coefficient counts.

\paragraph{Joint refinement.}
\label{sec:exp_coordinate}
We compare initialization, independent fitting, and joint refinement with
groups, intervals, BitWeave structure, routes, and \(T=8\) fixed. In one
Qwen3.5-2B conversion, the respective ten-task accuracies were 56.13\%,
56.24\%, and 56.35\%, and WikiText-2 perplexities were 11.68, 11.36,
and 11.27. Across three complete conversions, the corresponding
accuracies (mean \(\pm\) SD, in percent) were \(56.12\pm0.01\),
\(56.24\pm0.04\), and \(56.35\pm0.03\).

\subsection{Efficiency and Conversion Cost}
\label{sec:efficiency_conversion_cost}

\paragraph{Inference Efficiency.}
Including CATN encoding, CAGN routing, BitWeave lookup, and
final-position logits, CSND at \(T=8\) reduces batch latency
and peak GPU memory by 59.8\% and 30.8\% over Global-FS at
\(T=16\). At \(T=8\), it reduces latency by 25.7\% at a
2.99-GiB memory overhead
(Table~\ref{tab:inference_efficiency}).

\begin{table}[!htb]
  \centering
  \small
  \setlength{\tabcolsep}{4.2pt}
  \begin{tabular}[t]{@{}lccc@{}}
    \toprule
    Method & Batch (s) $\downarrow$ & Seq. (s) $\downarrow$ & Peak (GiB) $\downarrow$ \\
    \midrule
    Global-FS ($T=8$) & \underline{32.03} & \underline{2.00} & \textbf{18.94} \\
    Global-FS ($T=16$) & 59.23 & 3.70 & 31.70 \\
    \midrule
    \textbf{CSND ($T=8$, Ours)} & \textbf{23.81} & \textbf{1.49} & \underline{21.93} \\
    \bottomrule
  \end{tabular}
  \caption{Qwen3.5-2B prefill on one NVIDIA L20 in BF16 eager mode without caching.
  Three WikiText-2 batches each contain 16 sequences of 1,024 tokens.
  Batch is mean latency over nine synchronized runs, Seq.\ is batch time
  divided by 16, and Peak is maximum allocated GPU memory.}
  \label{tab:inference_efficiency}
\end{table}

\paragraph{Theoretical Energy.}
We estimate energy at 4.6~pJ per multiply--accumulate (MAC) and
0.9~pJ per spike-triggered accumulate (AC) following LAS~\cite{chen2026loss}
(Table~\ref{tab:theoretical_energy}). Relative to the ANN, CSND saves
35.04--39.13\% across four Qwen3.5 scales
(\mbox{Table~\ref{tab:supp-synaptic-energy}}).

\begin{table}[!htb]
  \centering
  \small
  \setlength{\tabcolsep}{2.2pt}
  \begin{tabular}[t]{@{}lccc@{}}
    \toprule
    Method & Firing (\%) & Synaptic ops. (G) & Energy (J) $\downarrow$ \\
    \midrule
    ANN & -- & 1,104 MAC & 5.08 \\
    Global-FS ($T=8$) & 42.4 & 3,742 AC & \underline{3.37} \\
    Global-FS ($T=16$) & 26.4 & 4,658 AC & 4.19 \\
    \midrule
    \textbf{CSND ($T=8$, Ours)} & 41.5 & 3,667 AC & \textbf{3.30} \\
    \bottomrule
  \end{tabular}
  \caption{Estimated synaptic energy for Qwen3.5-2B over the same set
  of operators. Firing is the MAC-weighted fraction \(N_{\mathrm{AC}}/(T N_{\mathrm{MAC}})\).}
  \label{tab:theoretical_energy}
\end{table}

\paragraph{Offline Conversion Cost.}
Table~\ref{tab:offline_conversion_cost} reports the cost of converting each
Qwen3.5 model with CSND. Total compute rises from 5.30 L20 GPU-hours for 2B
to 55.55 for 27B. At 27B, capture and joint refinement together account
for 35.20 GPU-hours (63.4\% of the total), while input profiling and
sensitivity probing together take 14.26 GPU-hours (25.7\%).

\begin{table}[!htb]
  \centering
  \small
  \setlength{\tabcolsep}{3.9pt}
  \begin{tabular}[t]{@{}lrrrr@{}}
    \toprule
    Operation & 2B & 4B & 9B & 27B \\
    \midrule
    Profile & 2.16 & 3.20 & 4.21 & 14.26 \\
    Differentiate & 1.81 & 2.19 & 2.89 & 6.09 \\
    Coordinate & 1.33 & 3.00 & 11.71 & 35.20 \\
    Total (GPU-h)            & 5.30 & 8.39 & 18.81 & 55.55 \\
    \midrule
    Peak aggregate memory (GiB) & 10.72 & 19.84 & 38.77 & 170.92 \\
    \bottomrule
  \end{tabular}
  \caption{CSND conversion across four Qwen3.5 sizes (L20 GPU-hours). Profile covers input profiling
  and sensitivity probing, Differentiate independent fitting, and Coordinate capture and
  joint refinement. Group clusters instances on CPU using stored profiles and requires no GPU computation.}
  \label{tab:offline_conversion_cost}
\end{table}

\section{Conclusion}
\label{sec:conclusion}

We introduce CSND to address phenotype--context mismatch through
context-wise grouping, spatial and temporal phenotype differentiation,
and circuit-aware coordination. Context-wise grouping improves accuracy
at fixed population counts and nearly matched stored capacity.
Across four Qwen3.5 scales, CSND at \(T=8\) outperforms Global-FS
at \(T=16\) in accuracy and perplexity, remaining within
0.12 percentage points of the ANN mean. Results on OPT further
support its cross-architecture applicability. These findings highlight
the value of context-specific neuronal differentiation over extending
a primitive-global temporal code, motivating further exploration
in larger and more diverse LLM architectures.

\bibliography{references}

\onecolumn
\appendix
\setcounter{secnumdepth}{1}
\setcounter{figure}{0}
\setcounter{table}{0}
\renewcommand{\thefigure}{S\arabic{figure}}
\renewcommand{\thetable}{S\arabic{table}}
\section*{Supplementary Scientific Analysis}
\section{Phenotype--Context Mismatch}
\label{app:matched-output-error}

Figure~\ref{fig:context-heterogeneity} shows how primitive inputs vary
across layers and sites. On Qwen3.5-2B with PIQA validation examples,
we test the downstream effect of matched primitive-output errors in
16 empirical quantile regions per site. Within each region and support
seed, we inject balanced perturbations \(\pm\delta\) on the same 32
output coordinates at target SSEs
\(\{3\times10^{-5},10^{-4},3\times10^{-4}\}\).
The realized SSE differs from the target by at most \(0.002\%\).

We average the two signs and fit the through-origin slope in
Eq.~\eqref{eq:matched_sse_signature}. Grouping and CAGN use final logit-KL
slopes. Hidden-state MSE slopes track regional ordering through depth.
The layer-3 profiles use 32 examples for Exp and 64 for Inverse.
The pointwise \(95\%\) intervals come from hierarchical bootstrap
resampling of support seeds and examples within each seed. The Exp
profile at layer 3 uses five support seeds.

\begin{figure}[!ht]
  \centering
  \begin{subfigure}[t]{0.48\linewidth}
    \centering
    \includegraphics[height=168bp]{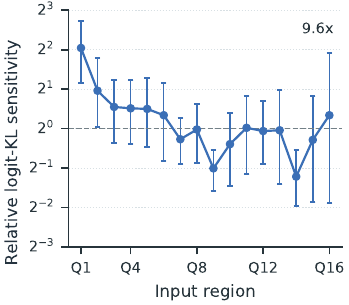}
    \caption{Exp endpoint sensitivity.}
    \label{fig:supp-exp-endpoint}
  \end{subfigure}\hfill
  \begin{subfigure}[t]{0.48\linewidth}
    \centering
    \includegraphics[height=168bp]{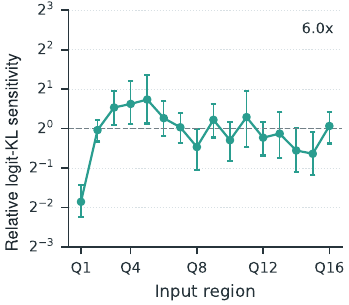}
    \caption{Inverse endpoint sensitivity.}
    \label{fig:supp-inverse-endpoint}
  \end{subfigure}\par\medskip
  \begin{subfigure}[t]{0.48\linewidth}
    \centering
    \includegraphics[height=168bp]{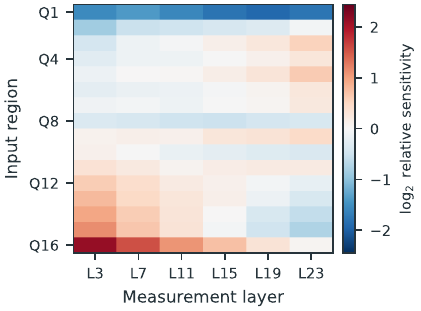}
    \caption{Inverse propagation.}
    \label{fig:supp-inverse-propagation}
  \end{subfigure}\hfill
  \begin{subfigure}[t]{0.48\linewidth}
    \centering
    \includegraphics[height=168bp]{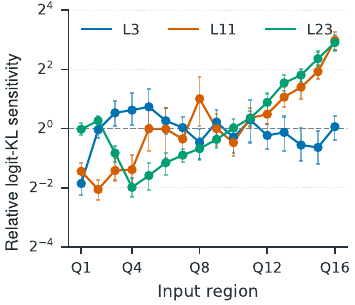}
    \caption{Intervention-layer dependence.}
    \label{fig:supp-inverse-layer-dependence}
  \end{subfigure}
  \caption{Matched-SSE sensitivity on Qwen3.5-2B. Panels (a)--(c) inject
  errors at layer 3. Panel (d) injects Inverse errors separately at
  layers 3, 11, and 23. In (a), (b), and (d), logit-KL slopes and interval
  endpoints are divided by the median regional slope of each profile.
  Colors in (c) show the base-2 logarithm of the ratio of each
  hidden-state MSE slope to its measurement-layer median.
  \(Q_1\)--\(Q_{16}\) index quantile regions estimated separately at each
  intervention site.}
  \label{fig:supp-matched-sse}
\end{figure}

At matched local SSE, the largest endpoint slope is \(9.6\times\) the
smallest for Exp and \(6.0\times\) for Inverse
(Figure~\ref{fig:supp-matched-sse}(a,b)). For Inverse, the Spearman
correlation between input quantile and hidden-state sensitivity falls
from \(0.968\) after intervention to \(-0.368\) at layer 23
(Figure~\ref{fig:supp-matched-sse}(c)). The Inverse endpoint profiles at
layers 11 and 23 peak in the upper tail, whereas layer 3 peaks at
lower quantiles (Figure~\ref{fig:supp-matched-sse}(d)). The regional
ordering thus depends on where the error enters the model.

\clearpage
\section{Context-Wise Grouping}
\label{app:grouping-thresholds}

CSND compares instances of the same primitive across layers and module
sites. Pairwise compatibility depends on input and sensitivity distances
and shared-region overlap. The random control in
Table~\ref{tab:ablation_organize}(b) forms 66 populations within strata
defined by primitive. The histogram-only and
sensitivity-only controls each produce 66 populations at
\(\tau_{\mathrm{in}}=4.2\) and \(\tau_{\mathrm{sens}}=3.8\), respectively,
with the unused distance criterion omitted.

\begin{table}[!ht]
  \centering
  \begin{tabular}{@{}ccccc@{}}
    \toprule
    \(\tau_{\mathrm{in}}\) & \(\tau_{\mathrm{sens}}\) & Populations
    & Avg. Acc. (\%) \(\uparrow\) & W2 PPL \(\downarrow\) \\
    \midrule
    0 & 0 & 272 & 56.39 & 11.25 \\
    1 & 2 & 91 & 56.38 & 11.22 \\
    \textbf{2} & \textbf{2} & 66 & 56.35 & 11.27 \\
    3 & 2 & 53 & 56.12 & 11.59 \\
    \bottomrule
  \end{tabular}
  \caption{Grouping thresholds on Qwen3.5-2B with a shared-region overlap
  cutoff of \(0.5\), \(M=8\), \(B=4\), \(T=8\), and \(q=2\).
  Calibration, fitting, refinement, and evaluation are held fixed.
  \((0,0)\) denotes per-instance fitting.}
  \label{tab:supp-thresholds}
\end{table}

Reducing the population count from 272 to 91 costs 0.01 percentage
points. The move from 91 to 66 removes a further \(27.5\%\) of populations
at a cost of 0.03 percentage points. Reducing the count to 53 gives a
larger drop of 0.23 percentage points and raises WikiText-2 perplexity
by 0.32. We adopt \((2,2)\) as a balance between parameter sharing and
conversion fidelity.

\section{Spatial Allocation with CAGN}
\label{app:cagn-fusion}

\begin{figure}[!ht]
  \centering
  \includegraphics[width=0.46\linewidth]{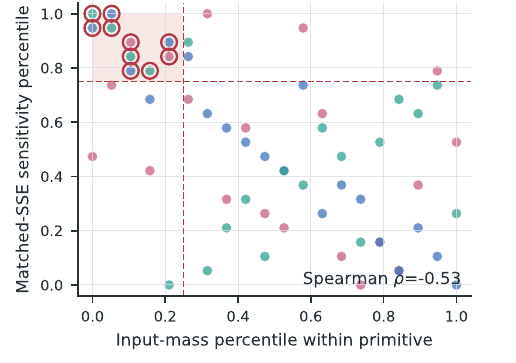}
  \caption{Within-primitive frequency and matched-SSE sensitivity
  percentiles for 60 regions. Dashed lines mark the 25th frequency and
  75th sensitivity percentiles. Circles mark the ten regions at or below
  the frequency cutoff and at or above the sensitivity cutoff.
  Pink, blue, and teal denote SiLU, Exp, and Inverse.}
  \label{fig:supp-cagn-ranks}
\end{figure}

We pool within-primitive ranks of frequency \(F\), complexity \(C\),
and sensitivity \(S\) over 60 fixed-coordinate allocation regions from
Qwen3.5-2B PIQA profiles. Appendix~\ref{app:matched-output-error} uses
16 per-site quantile regions for its perturbation experiment. The
Spearman correlations are \(\rho_{F,C}=0.59\), \(\rho_{F,S}=-0.53\),
and \(\rho_{C,S}=-0.70\). Figure~\ref{fig:supp-cagn-ranks} shows
the frequency and sensitivity ranks.

Addition preserves a contribution from \(\bar S\) at small \(\bar F\).
Equal weighting costs only 0.04 percentage points relative to the default.
Product and maximum fusion give lower accuracy and higher perplexity
under the same branch budget (Table~\ref{tab:supp-cagn-fusion}), supporting
additive fusion across the tested weightings.

\begin{table}[!ht]
  \centering
  \begin{tabular}{@{}lccc@{}}
    \toprule
    Fusion rule & \((\lambda_F,\lambda_C,\lambda_S)\)
    & Avg. Acc. (\%) \(\uparrow\) & W2 PPL \(\downarrow\) \\
    \midrule
    Additive (default) & \((0.50,0.25,0.25)\) & \textbf{56.35} & \textbf{11.27} \\
    Additive (equal weights) & \((1/3,1/3,1/3)\) & 56.31 & 11.32 \\
    Product \(\bar F\bar C\bar S\) & -- & 56.07 & 11.89 \\
    Maximum \(\max(\bar F,\bar C,\bar S)\) & -- & 55.91 & 12.57 \\
    \bottomrule
  \end{tabular}
  \caption{CAGN fusion rules on Qwen3.5-2B with the same functional
  populations, \(M=8\), \(B=4\), \(T=8\), \(q=2\), and calibration,
  fitting, refinement, and evaluation protocols.}
  \label{tab:supp-cagn-fusion}
\end{table}

\clearpage
\subsection{CAGN and CATN Capacity Budgets}

Table~\ref{tab:supp-branch-budgets} varies the CAGN and CATN budgets
one at a time. Raising \(M\) from 6 to 8 improves accuracy by
0.33 percentage points and reduces perplexity by 0.36. Above \(M=8\),
the tested budgets improve accuracy by at most 0.02 percentage points
and reduce perplexity by at most 0.06. Raising \(B\)
from 1 to 4 improves accuracy by 0.45 percentage points and reduces
perplexity by 0.70. Increasing \(B\) further yields at most 0.03
percentage points and 0.06 perplexity reduction. These small gains
at higher budgets support the defaults \(M=8\) and \(B=4\).

\begin{table}[!ht]
  \centering
  \begin{tabular}[t]{@{}ccc@{}}
    \toprule
    \multicolumn{3}{c}{(a) CAGN capacity} \\
    \cmidrule(lr){1-3}
    \(M\) & Avg. Acc. (\%) \(\uparrow\) & W2 PPL \(\downarrow\) \\
    \midrule
    1 & 53.32 & 13.68 \\
    4 & 55.69 & 11.94 \\
    6 & 56.02 & 11.63 \\
    \textbf{8} & \textbf{56.35} & \textbf{11.27} \\
    12 & 56.37 & 11.21 \\
    16 & 56.37 & 11.23 \\
    \bottomrule
  \end{tabular}\hspace{3em}%
  \begin{tabular}[t]{@{}ccc@{}}
    \toprule
    \multicolumn{3}{c}{(b) CATN capacity} \\
    \cmidrule(lr){1-3}
    \(B\) & Avg. Acc. (\%) \(\uparrow\) & W2 PPL \(\downarrow\) \\
    \midrule
    1 & 55.90 & 11.97 \\
    2 & 56.31 & 11.27 \\
    \textbf{4} & \textbf{56.35} & \textbf{11.27} \\
    8 & 56.37 & 11.24 \\
    16 & 56.38 & 11.21 \\
    \bottomrule
  \end{tabular}
  \caption{Representative capacity settings on Qwen3.5-2B at \(T=8\)
  and \(q=2\). Both sweeps share C4 calibration, grouping thresholds
  \((\tau_{\mathrm{in}},\tau_{\mathrm{sens}})=(2,2)\), and the fitting,
  refinement, and evaluation protocols. Panel (a) fixes \(B=4\), and
  panel (b) fixes \(M=8\).
  Bold rows indicate the default configuration.}
  \label{tab:supp-branch-budgets}
\end{table}

\section{Temporal Decoding with BitWeave}
\label{app:bitweave-capacity}

Table~\ref{tab:supp-decoder-capacity} nearly matches the decoder budget
\(66 M K(8,q)\) at \(T=8\), comparing more spatial branches with
second-order temporal interactions. Changing the branch count also
changes the input partition and the number of thresholds and resets.

\begin{table}[!ht]
  \centering
  \begin{tabular}{@{}lccccc@{}}
    \toprule
    Decoder & \(q\) & Branches per population & Decoder coeffs.
    & Avg. Acc. (\%) \(\uparrow\) & W2 PPL \(\downarrow\) \\
    \midrule
    FS & 1 & 33 & 19,602 & 56.22 & 11.31 \\
    BW-O2 & 2 & 8 & 19,536 & \textbf{56.35} & \textbf{11.27} \\
    \bottomrule
  \end{tabular}
  \caption{Spatial--temporal capacity trade-off on Qwen3.5-2B at \(T=8\).
  Both variants use the same 66 context-wise populations, calibration
  data, fitting steps, refinement protocol, and evaluation settings.}
  \label{tab:supp-decoder-capacity}
\end{table}

BW-O2 gains 0.13 percentage points and lowers perplexity by 0.04.
At fixed \(T\), the spike generator determines which of the at most
\(2^T\) binary trajectories are attainable. Higher decoder orders
enrich the functions on those trajectories. At \(q=T\), combining
the indicators \(\prod_{t:z_t^\star=1}z_t
\prod_{t:z_t^\star=0}(1-z_t)\) represents any function on the code space.

\section{Robustness and Generalization}
\label{app:robustness}

\subsection{Calibration-Corpus Robustness}

We repeat the full Qwen3.5-2B conversion at \(T=8\) with five calibration
sources, holding the calibration budget, branch budgets, and optimization
settings fixed. The resulting checkpoints are frozen and evaluated with
the same ten-task protocol and WikiText-2 perplexity. Only C4 is used for
the main evaluation. The other sources serve as robustness tests.

Across the tested sources, accuracy spans 0.05 percentage points,
WikiText-2 perplexity spans 0.02, and the number of functional populations
ranges from 62 to 67 (Table~\ref{tab:supp-calibration-corpora}).

\begin{table}[!ht]
  \centering
  \begin{tabular}{@{}lccc@{}}
    \toprule
    Calibration source & Avg. Acc. (\%) \(\uparrow\) & W2 PPL \(\downarrow\) & \# Pop. \\
    \midrule
    C4 (default) & 56.35 & 11.27 & 66 \\
    WikiText-2   & 56.33 & 11.26 & 67 \\
    PIQA         & 56.36 & 11.27 & 66 \\
    ARC-Easy     & 56.33 & 11.28 & 62 \\
    WinoGrande   & 56.31 & 11.27 & 66 \\
    \bottomrule
  \end{tabular}
  \caption{Calibration-corpus robustness on Qwen3.5-2B. Accuracy is the
  unweighted mean of ten tasks, W2 PPL is WikiText-2 perplexity, and
  \# Pop. counts the functional populations in the resulting conversion.}
  \label{tab:supp-calibration-corpora}
\end{table}

\subsection{Cross-Architecture Evaluation}
\label{app:opt-scale-evaluation}

CSND stays within 0.58 percentage points of the ANN at each OPT scale
(Table~\ref{tab:supp-opt-scales}). The largest decrease is 0.24
percentage points on OPT-30B. CSND at \(T=8\) exceeds reproduced LAS at
\(T=16\) by 0.22--0.61 percentage points across the four scales
(0.43 on average).

\begin{table}[!ht]
  \centering
  \begin{tabular}{@{}lccc@{}}
    \toprule
    Model & ANN (\%) & LAS (\(T=16\), \%) & CSND (\(T=8\), \%) \\
    \midrule
    OPT-2.7B & 61.35 & 61.32 & 61.93 \\
    OPT-6.7B & 64.32 & 64.14 & 64.36 \\
    OPT-13B  & 65.92 & 65.33 & 65.89 \\
    OPT-30B  & 66.72 & 66.16 & 66.48 \\
    \midrule
    Average & 64.58 & 64.24 & 64.67 \\
    \bottomrule
  \end{tabular}
  \caption{Mean accuracy over PIQA, ARC-Easy, OpenBookQA, WinoGrande,
  COPA, WSC273, and RTE. All methods use the same evaluation protocol
  within each model scale. The last row averages the four displayed scale
  scores equally.}
  \label{tab:supp-opt-scales}
\end{table}

\section{Multimodal Evaluation}
\label{app:multimodal}

We evaluate image-conditioned generation on RealWorldQA
test~\cite{xai2024realworldqa}, all 14 BLINK validation
configurations~\cite{fu2024blink}, all three POPE
configurations~\cite{li2023pope}, the HallusionBench image
split~\cite{guan2024hallusionbench}, MMStar
validation~\cite{chen2024mmstar}, and MME test~\cite{NEURIPS2025_d79a27cf}.

\paragraph{Conversion scope.}
All runs share the same image preprocessing and frozen BF16 vision tower,
including the visual-token projector. Global-FS and CSND convert only
the language backbone after projection. All methods share the multimodal
processor, model-specific chat template, generation settings, and
task-specific answer parser, with thinking disabled.

We report exact-match accuracy for RealWorldQA, accuracy for BLINK and
MMStar, overall accuracy for POPE, answer-level accuracy for
HallusionBench, and per-sample accuracy for MME.

\begin{table}[!ht]
\centering
\setlength{\tabcolsep}{4.5pt}
\begin{tabular}{@{}llccccccc@{}}
\toprule
Model & Method & RWQA & BLINK & POPE & Hall. & MMStar & MME & Avg. (\%) \\
\midrule
\multirow{4}{*}{\shortstack[l]{Qwen3.5\\(2B)}}
& ANN & 66.41 & 38.98 & 89.44 & 67.61 & 19.20 & 80.03 & 60.28 \\
& Global-FS ($T=8$) & 62.09 & 32.35 & 86.47 & 64.77 & 16.47 & 78.52 & 56.78 \\
& Global-FS ($T=16$) & 63.92 & 34.46 & 88.47 & 66.77 & 18.53 & 80.54 & 58.78 \\
& CSND ($T=8$, Ours) & 64.84 & 35.30 & 89.27 & 67.61 & 19.40 & 81.38 & 59.63 \\
\midrule
\multirow{4}{*}{\shortstack[l]{Qwen3.5\\(4B)}}
& ANN & 74.90 & 46.03 & 88.88 & 70.14 & 49.87 & 85.85 & 69.28 \\
& Global-FS ($T=8$) & 72.03 & 43.24 & 86.12 & 67.19 & 46.13 & 82.94 & 66.28 \\
& Global-FS ($T=16$) & 73.73 & 45.13 & 88.02 & 69.09 & 48.33 & 84.79 & 68.18 \\
& CSND ($T=8$, Ours) & 74.51 & 46.03 & 88.79 & 69.93 & 49.27 & 85.59 & 69.02 \\
\midrule
\multirow{4}{*}{\shortstack[l]{Qwen3.5\\(9B)}}
& ANN & 74.38 & 66.12 & 89.40 & 72.24 & 54.20 & 88.42 & 74.13 \\
& Global-FS ($T=8$) & 71.90 & 63.65 & 86.69 & 69.72 & 51.27 & 85.59 & 71.47 \\
& Global-FS ($T=16$) & 73.99 & 65.91 & 88.99 & 71.92 & 53.13 & 87.78 & 73.62 \\
& CSND ($T=8$, Ours) & 74.90 & 66.70 & 89.82 & 72.87 & 54.00 & 88.67 & 74.49 \\
\midrule
\multirow{4}{*}{\shortstack[l]{Qwen3.5\\(27B)}}
& ANN & 78.69 & 73.65 & 89.41 & 76.87 & 58.40 & 90.65 & 77.95 \\
& Global-FS ($T=8$) & 75.95 & 70.86 & 86.92 & 74.34 & 55.40 & 87.45 & 75.15 \\
& Global-FS ($T=16$) & 77.52 & 72.91 & 88.72 & 76.13 & 57.40 & 89.39 & 77.01 \\
& CSND ($T=8$, Ours) & 78.30 & 73.75 & 89.46 & 76.97 & 58.20 & 90.23 & 77.82 \\
\bottomrule
\end{tabular}
\caption{Multimodal results on four Qwen3.5 scales. RWQA denotes
RealWorldQA and Hall. denotes HallusionBench. Scores are percentages,
and Avg. is the unweighted mean of the six task scores. The vision
tower is frozen and shared across rows.}
\label{tab:supp-multimodal}
\end{table}

CSND at \(T=8\) improves on Global-FS at \(T=16\) in all 24
model--task comparisons. Averaged across the four scales, CSND
scores \(70.24\%\), compared with \(69.40\%\) for Global-FS
and \(70.41\%\) for the ANN. These results show that the converted
language backbone preserves task fidelity under visual conditioning
from the same BF16 vision tower.

\clearpage
\section{Theoretical Synaptic Energy Across Model Scales}
\label{app:synaptic-energy}

Following LAS~\cite{chen2026loss}, we estimate synaptic energy from
arithmetic-operation counts. The respective costs of a multiply--accumulate
(MAC) and a spike-triggered accumulate (AC) are
\[
  \varepsilon_{\mathrm{MAC}}=4.6~\mathrm{pJ},
  \qquad
  \varepsilon_{\mathrm{AC}}=0.9~\mathrm{pJ}.
\]
Let \(N_{\mathrm{ANN}}^{\mathrm{MAC}}\) denote the reference ANN's dense
MAC count and \(N_{\mathrm{CSND}}^{\mathrm{AC}}\) the corresponding
event-driven accumulation count. The matched-scope energies are
\begin{align}
 E_{\mathrm{ANN}}^{\mathrm{ideal}}
   &=N_{\mathrm{ANN}}^{\mathrm{MAC}}\varepsilon_{\mathrm{MAC}},\\
 E_{\mathrm{CSND}}^{\mathrm{ideal}}
   &=N_{\mathrm{CSND}}^{\mathrm{AC}}\varepsilon_{\mathrm{AC}}.
\end{align}

\paragraph{Operation-counting convention.}
We count each multiply--accumulate once and halve profiler counts
that assign two floating-point operations to a MAC. For operator
\(\ell\), let \(N_\ell^{\mathrm{MAC}}\) be its dense count on the
same inputs, \(T_\ell\) its simulation horizon, and \(\bar r_\ell\)
its observed presynaptic firing fraction per step. The counts are
\[
 N_{\mathrm{CSND},\ell}^{\mathrm{AC}}
   = T_\ell\bar r_\ell N_\ell^{\mathrm{MAC}},
 \qquad
 N_{\mathrm{CSND}}^{\mathrm{AC}}
   = \sum_\ell T_\ell\bar r_\ell N_\ell^{\mathrm{MAC}}.
\]
The executed spike tensors supply the event counts. Each spike contributes
one accumulation per connected postsynaptic target, so the accumulation
count weights spikes by their operator fan-out. ANN and CSND use identical
prompts, tokenization, valid-token masks, and operator scope.

\paragraph{Energy ratio and saving.}
Writing \(N_{\mathrm{ANN}}^{\mathrm{MAC}}=\sum_\ell
N_\ell^{\mathrm{MAC}}\) over the matched operators gives
\[
 \rho_E = \frac{E_{\mathrm{CSND}}^{\mathrm{ideal}}}
                {E_{\mathrm{ANN}}^{\mathrm{ideal}}}
        = \frac{\varepsilon_{\mathrm{AC}}}{\varepsilon_{\mathrm{MAC}}}
          \frac{\sum_\ell T_\ell\bar r_\ell N_\ell^{\mathrm{MAC}}}
               {\sum_\ell N_\ell^{\mathrm{MAC}}},
 \qquad
 \eta_E=1-\rho_E.
\]
The saving in percent is \(100\eta_E\). For example, the Qwen3.5-2B
counts in Table~\ref{tab:theoretical_energy} yield approximately
\(5.08\) J from \(1{,}104\) G MACs and \(3.30\) J from \(3{,}667\) G ACs.

\begin{table}[!ht]
  \centering
  \begin{tabular}{@{}lccc@{}}
    \toprule
    Model & ANN (J) & CSND (J) & Saving (\%) \\
    \midrule
    Qwen3.5-2B  & 5.08  & 3.30  & 35.04 \\
    Qwen3.5-4B  & 11.28 & 7.27  & 35.55 \\
    Qwen3.5-9B  & 21.35 & 13.67 & 35.97 \\
    Qwen3.5-27B & 68.74 & 41.84 & 39.13 \\
    \bottomrule
  \end{tabular}
  \caption{Estimated synaptic energy for CSND at \(T=8\) on the shared
  prompt suite, using matched operator counts for each ANN--CSND pair.}
  \label{tab:supp-synaptic-energy}
\end{table}

\paragraph{Relation to GPU measurements.}
Table~\ref{tab:supp-synaptic-energy} accounts for arithmetic on the
matched synaptic operators. Measured GPU latency in
Figure~\ref{fig:bitweave_accuracy_cost} also reflects neuron-state updates,
interval selection, BitWeave feature construction, memory traffic, and
kernel launches. Device energy would additionally depend on hardware
power characteristics, including static power.

\end{document}